%% file: root.tex
\documentclass[letterpaper, 10 pt, conference]{ieeeconf}  

\IEEEoverridecommandlockouts                              

\usepackage{graphics} 
\usepackage{epsfig} 
\usepackage{times} 
\usepackage{amsmath} 
\usepackage{amssymb}  
\usepackage{url}
\usepackage{graphicx}
\usepackage{subcaption}
\usepackage{booktabs}
\usepackage{placeins}
\usepackage{stfloats}

\let\labelindent\relax 
\usepackage{enumitem}

\title{\LARGE \bf
Interpretable Prediction of Human Drivers’ Crossing Order and Pre-Entry Speed Reduction in Unprotected Left-Turn Interactions
}

\author{Yu Chul Lee and Junmin Wang, \textit{IEEE Fellow}
\thanks{Authors are with the Walker Department of Mechanical Engineering, University of Texas at Austin. Email:
        {\tt\small ycleeag@utexas.edu, jwang@austin.utexas.edu}.}%
}

\begin{document}

\maketitle
\thispagestyle{empty}
\pagestyle{empty}

\begin{abstract}
Understanding and predicting human driving behavior during interactive maneuvers is important for autonomous and intelligent vehicles. This study evaluates the prediction of two outcomes in unprotected left-turn interactions: crossing order and pre-entry speed reduction. Using data from 14 human drivers, we compare SHAP-selected Explainable Boosting Machines (EBMs) with simpler reference models under leave-one-driver-out evaluation and examine the fitted relationships. Across 111 encounters included in crossing-order analysis, prediction achieved areas under the receiver operating characteristic curve (AUC) of 0.924 for the EBM and 0.943 for clearance-time logistic regression, indicating no demonstrated advantage from additional selected features. The speed-reduction prediction improved as later vehicle motion became available, with EBM R² increasing from 0.294 at 55 m to 0.619 at 30 m. Speed-reduction prediction errors were higher at MAE 23.70 when crossing order was incorrectly predicted, compared with 14.46 when correctly predicted. We also reconstruct human drivers' average speed reduction profile from crossing-order probabilities and order-conditioned speed reduction profiles. The reconstruction captures the broad inverted-U pattern. These findings characterize the predictive capabilities and limitations of interpretable driver-behavior models in controlled interactions.
\end{abstract}

\section{Introduction}
\vspace{-1mm}
\input{content/1_introduction}

\section{Related Works}
\vspace{-1mm}

\input{content/2_related_works}

\section{Methodology}
\vspace{-1mm}

\input{content/3_method}

\section{Experimental Setup}
\vspace{-1mm}

\input{content/4_experiment}

\section{Results}
\vspace{-1mm}

\input{content/5_results}

\FloatBarrier
\section{Conclusions and Future Work}
\vspace{-1mm}

\input{content/6_conclusion}



\

\bibliographystyle{IEEEtran}  
\vspace{-2mm}
\bibliography{references}

\end{document}

%% file: content/1_introduction.tex
Predicting how human drivers respond to traffic interactions is important for autonomous vehicles, advanced driver-assistance systems, and human--machine interaction. Human driving behavior is variable, uncertain, and context-dependent, making accurate prediction challenging. Although predictive models can estimate driving outcomes from observed vehicle states, performance measures alone provide limited insight into which variables contribute to their predictions or under what conditions those predictions may be inaccurate \cite{kuznietsov2024explainable}. Evaluating such driving models therefore requires assessing predictive performance and examining the relationships represented by the fitted models.

\begin{figure}[t]
    \centering
    \includegraphics[width=1\linewidth]{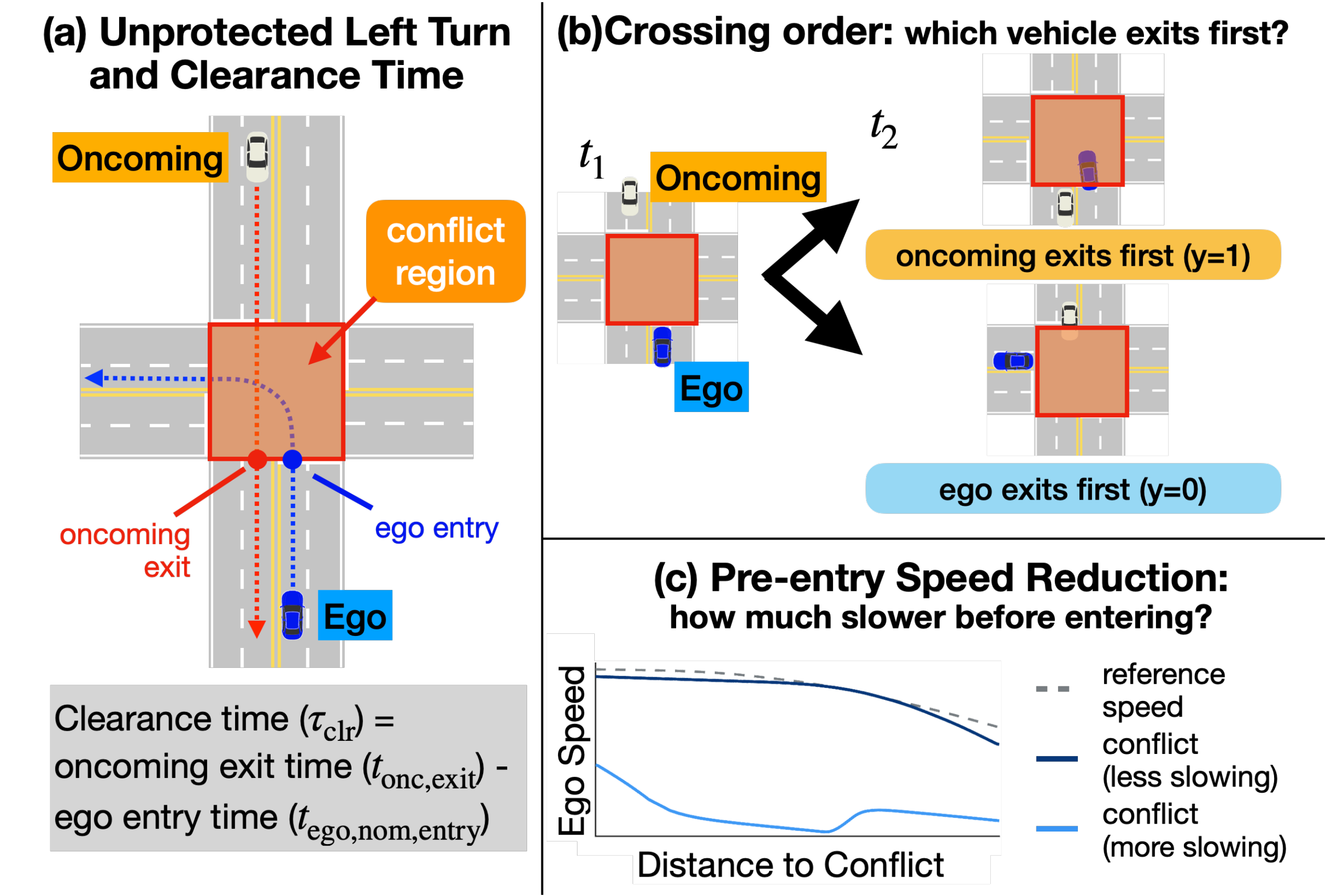}
    \caption{\small Overview of the unprotected left-turn scenario and prediction targets. (a) Clearance time is the difference between projected oncoming exit time and nominal ego entry time. (b) Crossing order indicates which vehicle exits the conflict region first. (c) Pre-entry speed reduction measures the ego vehicle's reference-normalized positive speed deficit over the final 20 m before entry.}
    \label{fig:overview}
    \vspace{-6mm}
\end{figure}

We combine predictive evaluation and model interpretation using driving simulator data from 14 human drivers in a unprotected left-turn (ULT) scenario. We examine how vehicle-state variables are associated with two predicted outcomes: crossing order and pre-entry speed reduction. Crossing order identifies which vehicle exits the conflict region first, allowing us to assess how well initial vehicle states predict the eventual interaction outcome. Pre-entry speed reduction quantifies the turning driver's speed adjustment, allowing us to assess how prediction performance changes as later vehicle-motion observations become available. Fig.~\ref{fig:overview} provides an overview of the ULT interaction, the clearance-time measure, and the two prediction targets considered in this study.

ULTs provide a setting for studying these outcomes. A turning driver must assess oncoming traffic while regulating speed as they approach the intersection. Traffic conditions, road geometry, and vehicle trajectories all shape this interaction \cite{zhao2023unprotected}. Because encounters with the same exit order can involve different speed profiles, predictive performance should be evaluated separately for crossing order and speed reduction.

We use SHAP to rank candidate state variables and Explainable Boosting Machines (EBMs) to model their relationships with each prediction target. SHAP has been used to interpret driving and lane-change models \cite{cui2022interpretation,li2023explaining}, while EBMs represent nonlinear feature relationships through directly inspectable functions \cite{lou2013accurate}. Our SHAP analysis identifies clearance time as an influential feature in the fitted prediction models. Clearance time is the projected time at which the oncoming vehicle exits the conflict region minus the ego vehicle's nominal entry time. This measure summarizes the relative timing of the potential conflict in a single variable.

To understand the role of clearance time in each outcome, we compare predictions based on clearance time along with those from the SHAP-selected EBM. Evaluating both models on held-out drivers helps determine how well this single timing measure describes exit order and pre-entry speed reduction, and whether additional vehicle-state information improves either prediction. This comparison complements the feature analysis by testing whether additional state variables improve held-out prediction beyond clearance time alone.

The main findings of this work are as follows:
\begin{enumerate}[leftmargin=*]
    \item Clearance time alone predicted exit order well for held-out drivers. The SHAP-selected EBM did not show evidence that additional state variables improve exit-order prediction in this setting.
    \item On matched encounters, pre-entry speed reduction MAE was 23.70 when exit order was predicted incorrectly and 14.46 when it was predicted correctly. The association links the two prediction tasks while showing that correct exit-order prediction still leaves speed reduction error.
    \item Average speed reduction pattern can be described by changes in crossing-order probabilities and the speed reduction within each group. Sparse ego-first data and sensitivity to the fitted form do not support a stable peak.
    \item Pre-entry speed reduction forecasts improved near the intersection as more vehicle approaching motion became observable. This distinguishes early prediction from forecasting the remaining approach as it unfolds.
\end{enumerate}

%% file: content/2_related_works.tex
Previous studies have examined how traffic interactions and individual driving styles affect vehicle trajectories. For ULTs, Zhao et al.\ modeled the paths of turning and opposing-through vehicles using optimal control and evaluated how intersection geometry and traffic volume affect their spatial distribution \cite{zhao2023unprotected}. Abdelraouf et al.\ combined graph convolutional and recurrent networks to predict vehicle trajectories, then adapted the model to individual drivers using their driving data \cite{abdelraouf2023interaction}. These studies address where vehicles travel and how their trajectories vary. Here, we examine two summaries of a left-turn encounter: which vehicle exits the conflict region first and how much the turning vehicle slows during its intersection-approaching.

Interpretable methods provide a way to examine the variables used by a prediction model. SHAP assigns contributions to input features for individual predictions \cite{lundberg2017unified} and has been applied to driving decision models, including lane changing \cite{cui2022interpretation,li2023explaining}. Additive models offer another approach: they represent predictions through fitted functions of individual variables and, where included, pairs of variables. Lou et al.\ showed how these functions can capture nonlinear relationships while remaining directly inspectable \cite{lou2013accurate}. Feature dependence also matters when interpreting predictions. Aas et al.\ showed that ignoring dependence between inputs can distort Shapley-value explanations \cite{aas2021explaining}.

This paper brings prediction and interpretation for the two encounter outcomes. We use SHAP to select state variables and an EBM to inspect their fitted relationships with exit order and pre-entry speed reduction. We then compare held-out-driver predictions with clearance-time baselines to assess whether the additional variables improve prediction. The focus is on what the early encounter state reveals about each outcome and how their prediction errors are related.

%% file: content/3_method.tex
\subsection{Prediction Targets and Clearance-Time Definition}

We predict two outcomes of each unprotected left-turn encounter: crossing order and pre-entry speed reduction. Crossing order describes which vehicle exits the conflict region first, while pre-entry speed reduction measures how much the ego vehicle reduces its speed before entering the region. Crossing order is predicted from the first recorded encounter state, when the ego vehicle is 60.3--80.0~m before the intersection center. Pre-entry speed reduction is predicted from this early state and at subsequent observation points nearer the intersection. Evaluating both outcomes allows us to examine whether crossing-order accuracy is associated with speed-reduction prediction accuracy.

The crossing-order target is 1 when the oncoming vehicle exits first and 0 when the ego vehicle exits first. For pre-entry speed reduction, each driver's conflict-free trials provide a reference speed profile. We define the target as
\begin{equation}
D=\frac{100}{L}\int_{s_a}^{s_b}
\frac{\max\{v_{\mathrm{ref},d}(s)-v_{\mathrm{ego}}(s),0\}}
{\max\{v_{\mathrm{ref},d}(s),v_{\min}\}}\,\mathrm{d}s .
\label{eq:slowing-target}
\end{equation}
Here, $s$ is longitudinal position and $d$ identifies the driver. The reference speed $v_{\mathrm{ref},d}(s)$ and observed ego speed $v_{\mathrm{ego}}(s)$ are in km/h. The positive speed deficit measures slowing relative to the reference. The denominator normalizes this difference, with a floor of $v_{\min}=5$~km/h. Speeds above the reference contribute zero.

The endpoints $s_a$ and $s_b$ bound the recorded samples in the final 20~m before entry. For observations within this window, only the portion still ahead is used. We use trapezoidal integration and normalize by $L=\max\{s_b-s_a,1~\mathrm{m}\}$. Multiplication by 100 expresses $D$ as a percentage. The reference profile also supplies nominal ego entry time, so both tasks use driver-specific reference information.

We use clearance time to summarize the initial traffic conflict:
\begin{equation}
\tau_{\mathrm{clr}}=\widehat{t}_{\mathrm{onc,exit}}-\widehat{t}_{\mathrm{ego,nom,entry}} .
\label{eq:clearance-time}
\end{equation}
The $\widehat{t_*}$ denote estimated times. The first term is the oncoming vehicle's projected exit time under constant speed. The second is the ego vehicle's nominal entry time from its reference profile. Positive clearance time indicates that projected oncoming exit occurs after nominal ego entry. We also retain a distinct nominal-gap measure, which uses projected oncoming \emph{entry} time instead of exit time.

\subsection{SHAP-Based Feature Selection and Prediction Models}

To test whether vehicle-state information improves prediction beyond clearance time, we construct a SHAP-selected EBM for each outcome. SHAP ranks inputs by their mean absolute contributions to a training-data random forest model. The EBM then combines nonlinear functions of the retained inputs into an additive score:
\begin{equation}
g(\mathbf{x},d)=\beta_0+\sum_{j\in\mathcal{S}}f_j(x_j)
+\delta_{\mathrm{driver}}(d) .
\label{eq:ebm-prediction}
\end{equation}
Here, $\mathbf{x}$ is the feature vector, $x_j$ is its $j$th component, and $\mathcal{S}$ is the selected or fixed feature set. The intercept $\beta_0$ provides the baseline score. Each $f_j$ is a feature-response function learned from the training data using shallow trees. The driver offset $\delta_{\mathrm{driver}}(d)$ is estimated from training encounters and set to zero for a held-out driver. In this study, pairwise terms are not fitted.

We fit separate EBMs for crossing order and pre-entry speed reduction, with speed reduction models trained at each observation point. For crossing order, $g$ is a log-odds score converted to oncoming-first probability by $\widehat{p}_{\mathrm{onc}}(\mathbf{x},d)=[1+\exp\{-g(\mathbf{x},d)\}]^{-1}$. For speed reduction, the prediction is $\widehat{D}(\mathbf{x},d)=g(\mathbf{x},d)$ on the percentage scale defined in~\eqref{eq:slowing-target}. 

Feature selection is repeated for each held-out driver. The first stage ranks ego and oncoming speeds, distances, lateral positions, ego longitudinal position, ego yaw rate, and clearance time. We consider derived timing and interaction variables only when their component state variables are retained. Each stage retains variables accounting for 90\% of cumulative SHAP importance. Before applying this rule in the second stage, we remove lower-ranked variables with absolute Spearman correlation of at least 0.8 with a retained variable. We compute interventional SHAP values using a 500-tree random forest for the first ranking and conditional SHAP values using a 100-tree random forest for the second. Each ranking stage uses an internal 70/30 training/validation split.

For crossing order, we compare the selected EBM with clearance-time logistic regression. Five internal training-driver splits tune the EBM over 10--300 rounds, with learning rate 0.05, minimum leaf size 10, and at most two splits per tree.

For speed reduction, we evaluate predictions at 55, 45, 35, and 30 m as more approach motion becomes observable. At each distance, we compare the SHAP-selected EBM with a clearance-only gap curve, $c+A\exp[-(\tau-\mu)^2/(2\sigma^2)]$, with penalized training-driver deviations in its intercept and amplitude.

Two additional benchmarks assess the value of feature selection and observed ego motion. The fixed-feature EBM uses clearance time, ego and oncoming speeds and distances, nominal ego arrival time, prior speed reduction, recent acceleration, and speed relative to the reference. The momentum-only model uses ridge-regularized linear regression on the largest prior speed deficit, acceleration over the preceding 0.5~s, and speed relative to the reference.

Both speed reduction EBMs use the same tuning procedure, with five internal driver splits, 10--200 boosting rounds, leaf sizes of 10 or 20, learning rate 0.03, and at most two splits per tree. Feature selection and tuning use only training drivers. At each distance, all four models predict the same speed reduction target, enabling direct comparison on held-out drivers.

\subsection{Average Speed Reduction Across Crossing-Order Groups}

The predictive evaluation measures performance on individual encounters. We also examine the shape of the fitted average speed reduction curve across clearance time. The average combines encounters with different crossing orders and potentially different speed reduction profiles. We examine how these groups contribute to the overall pattern.

For each clearance-time value, we estimate the probability of oncoming-first crossing order and the conditional mean speed reduction for each crossing-order group. We then calculate the overall average speed reduction as the weighted average of the two group-specific curves:
\begin{equation}
\widehat{D}(\tau)=\widehat{p}_{\mathrm{onc}}(\tau)\widehat{m}_{\mathrm{onc}}(\tau)+[1-\widehat{p}_{\mathrm{onc}}(\tau)]\widehat{m}_{\mathrm{ego}}(\tau).
\label{eq:mixture}
\end{equation}
Here, $\widehat{p}_{\mathrm{onc}}$ is the fitted probability that the oncoming vehicle exits first, and $\widehat{m}_{\mathrm{onc}}$ and $\widehat{m}_{\mathrm{ego}}$ are the fitted speed reduction curves within the two observed groups. This full-cohort fit describes the average pattern; it is not the gap-curve predictor evaluated on held-out drivers in Table~\ref{tab:forecast}. It does not assume that drivers make two sequential decisions. The reconstruction examines how crossing-order probabilities and group-specific speed reduction contribute to the overall average.

To assess sensitivity to model specification,
we compare alternative order-conditioned speed reduction models. Specifically,
we compare a quadratic relationship for oncoming-first
encounters with a linear relationship for ego-first
encounters against a simpler specification using a
linear oncoming-first relationship and a constant
ego-first relationship. We assess maximum locations using driver-level bootstrap resampling. This assesses descriptive stability, not predictive performance.

%% file: content/4_experiment.tex
We evaluate the two prediction tasks in the controlled unprotected-left-turn (ULT) scenario shown in Fig.~\ref{fig:overview}(a). The scenario contains the ego vehicle making a left turn and one oncoming vehicle travelling in the opposite direction. The recorded state includes ego position ($x_{ego},y_{ego}$), velocity ($v_{ego}$), and yaw angle ($\theta_{ego}$), together with oncoming position ($x_{onc},y_{onc}$) and velocity ($v_{onc}$).
    
\begin{figure}
    \centering
    \includegraphics[width=0.8\linewidth]{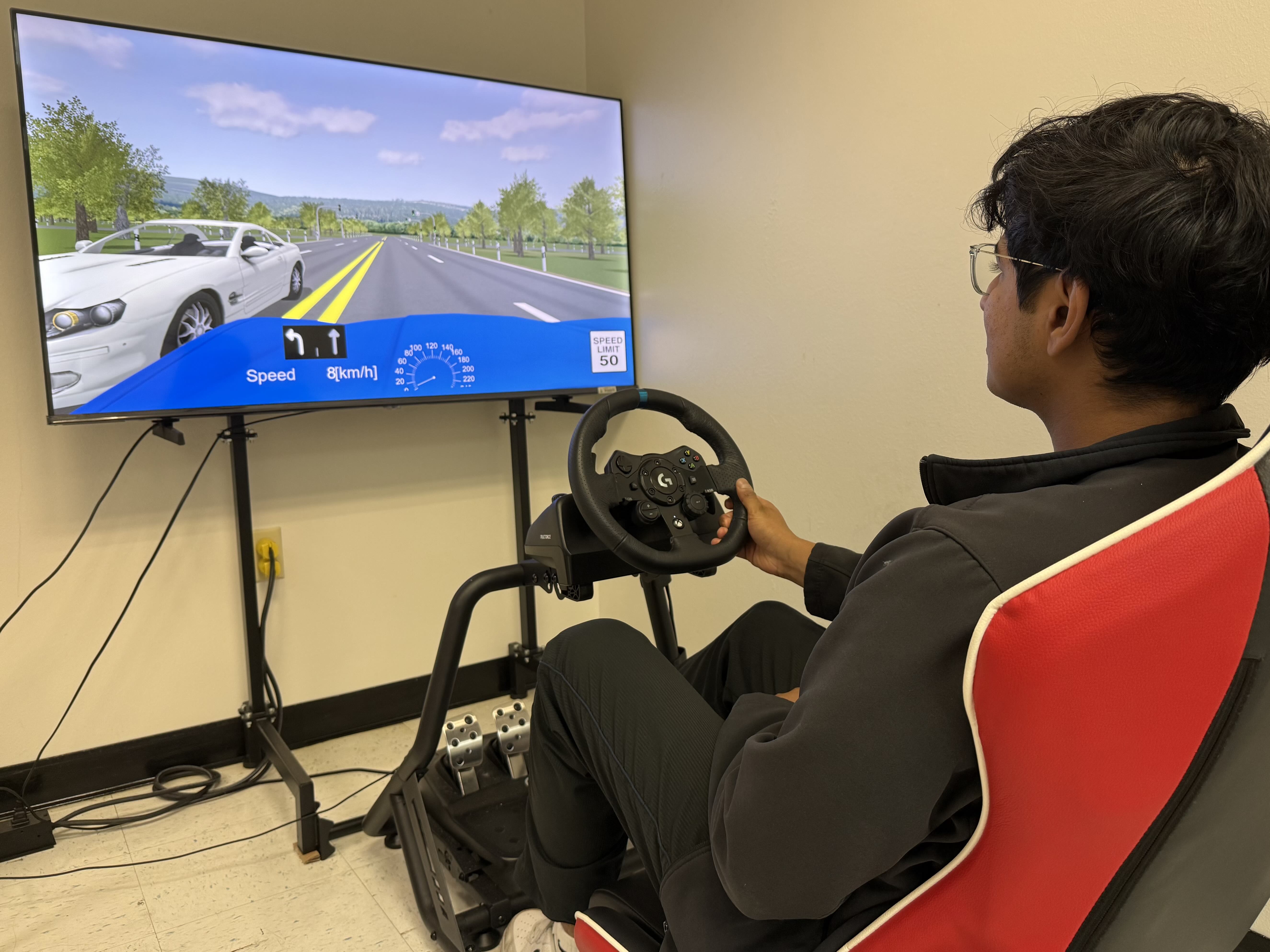}
    \caption{\small Human driving simulator experimental setup.}
    \label{fig:simulator}
    \vspace{-6mm}
\end{figure}
\subsection{Unprotected left-turn simulator study}

We conducted a human-in-the-loop driving simulator study to characterize driving behavior in a controlled ULT scenario. In this preliminary within-participants study, 14 licensed drivers (ages 20--52; mean driving experience: 6 years) completed the ULT scenario using the simulator shown in Fig.~\ref{fig:simulator}. Before the experiment, participants were informed of simulator-sickness risks and their right to withdraw at any time. No participants reported conditions that would prevent safe participation. Data were collected in accordance with the applicable Institutional Review Board (IRB) requirements.

We generated 20 scenario configurations using Latin hypercube sampling (LHS) over the oncoming vehicle's initial speed and position. Each driver was assigned the same 20 configurations, and longitudinal and lateral control actions were recorded. Of 280 planned exposures, 274 traces were available. After excluding 13 nonstandard traces and two conflict-free traces without usable reference profiles, 259 exposures were retained (198 conflict and 61 conflict-free).

\subsection{Evaluation protocol}

The crossing-order cohort includes 111 conflict encounters with positive clearance time (71 oncoming-first), while the speed reduction cohort includes all 198 conflict encounters. Crossing order is predicted from the first recorded state, when ego vehicle is 60.3--80.0~m from the intersection center (median 77.7~m). Speed reduction is predicted at 55, 45, 35, and 30~m from the intersection center. Each held-out driver's conflict-free trials provide the reference profile; model fitting, SHAP selection, and EBM tuning use only training-driver conflict encounters. Crossing-order prediction is evaluated using the area under the receiver operating characteristic curve (AUC) and log loss. Speed-reduction prediction is evaluated using pooled \(R^2\), root mean squared error (RMSE), and mean absolute error (MAE). RMSE and MAE are reported in percentage points.

We estimate confidence intervals using driver-level bootstrap resampling to assess variability across drivers. Performance metrics are recomputed from saved held-out predictions without model refitting. These intervals reflect driver-level resampling variability but exclude uncertainty from model fitting, tuning, and feature selection.


%% file: content/5_results.tex
The analysis includes 198 conflict encounters and 61 conflict-free encounters from 14 drivers. We first evaluate crossing-order prediction from the initial encounter state, followed by continuous pre-entry speed reduction prediction at different approach distances. We then examine their associated prediction errors and the average speed reduction pattern across clearance time.

\begin{table}[t]
\caption{\small Held-out-driver crossing-order prediction on 111 positive-clearance encounters.}
\label{tab:choice}
\centering
\footnotesize
\begin{tabular}{lrr}
\toprule
Model & AUC & Log loss \\
\midrule
SHAP-selected EBM & 0.924 & 0.323 \\
Clearance-time logistic & 0.943 & 0.299 \\
\bottomrule
\end{tabular}
\end{table}

\begin{figure}[t]
\centering
\includegraphics[width=\columnwidth]{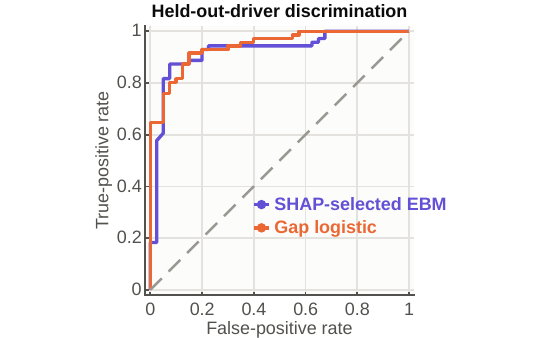}
\caption{\small Held-out-driver crossing-order prediction ($n=111$). The diagonal is chance discrimination.}
\label{fig:choice-prediction}
\vspace{-6mm}
\end{figure}

\begin{table}[b]
\caption{\small Held-out-driver speed reduction forecasts ($n=198$). 95\% driver-cluster intervals use 5,000 resamples of the saved predictions; RMSE and MAE are reported in percentage points.}
\label{tab:forecast}
\centering
\scriptsize
\renewcommand{\arraystretch}{0.85}
\begin{tabular}{llrrr}
\toprule
Distance & Model & $R^2$ [95\% CI] & RMSE & MAE \\
\midrule
55 m & SHAP-selected EBM & 0.294 [0.110, 0.393] & 15.80 & 12.45 \\
& Fixed-feature EBM & 0.303 [0.138, 0.392] & 15.71 & 12.55 \\
& Gap curve & 0.262 [0.116, 0.345] & 16.16 & 13.10 \\
& Momentum & 0.070 [$-0.152$, 0.190] & 18.14 & 14.73 \\
45 m & SHAP-selected EBM & 0.390 [0.220, 0.507] & 14.69 & 11.37 \\
& Fixed-feature EBM & 0.417 [0.256, 0.522] & 14.37 & 11.19 \\
& Gap curve & 0.250 [0.106, 0.332] & 16.29 & 13.33 \\
& Momentum & 0.255 [0.090, 0.373] & 16.23 & 13.21 \\
35 m & SHAP-selected EBM & 0.522 [0.359, 0.633] & 13.01 & 9.83 \\
& Fixed-feature EBM & 0.531 [0.369, 0.644] & 12.89 & 9.83 \\
& Gap curve & 0.224 [0.083, 0.311] & 16.57 & 13.68 \\
& Momentum & 0.500 [0.328, 0.619] & 13.30 & 10.30 \\
30 m & SHAP-selected EBM & 0.619 [0.447, 0.735] & 11.62 & 8.93 \\
& Fixed-feature EBM & 0.674 [0.549, 0.760] & 10.76 & 8.15 \\
& Gap curve & 0.215 [0.080, 0.299] & 16.69 & 13.79 \\
& Momentum & 0.595 [0.412, 0.725] & 11.98 & 9.18 \\
\bottomrule
\end{tabular}
\renewcommand{\arraystretch}{1}
\end{table}

\begin{figure}[h]
\centering
\includegraphics[width=1\columnwidth]{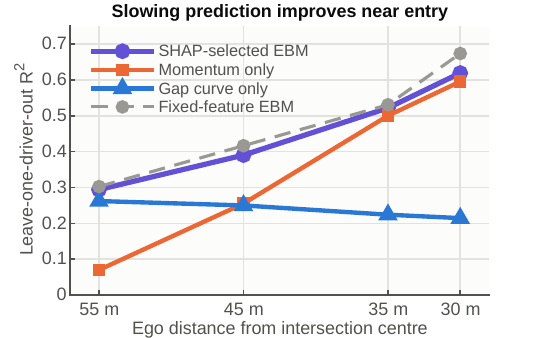}
\caption{\small Held-out-driver speed-reduction prediction across approach distances ($n=198$). Table~\ref{tab:forecast} reports uncertainty and errors.}
\label{fig:slowing-forecast}
\vspace{-6mm}
\end{figure}

\label{sec:results-profile}
\begin{figure*}[h]
\centering
\begin{subfigure}[b]{0.45\textwidth}
\centering\includegraphics[width=\linewidth]{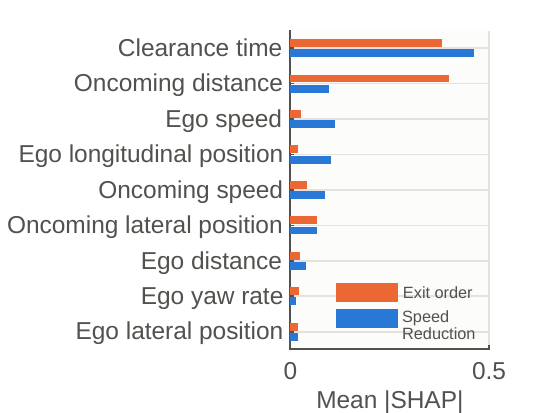}
\caption{First-stage feature attribution.}
\end{subfigure}\hspace{-0.025\textwidth}%
\begin{subfigure}[b]{0.55\textwidth}
\centering\includegraphics[width=\linewidth]{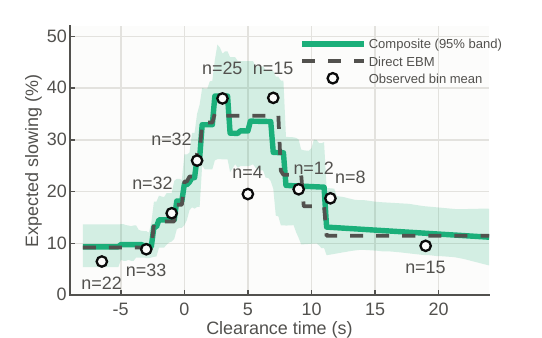}
\caption{Clearance-time speed reduction (slowing) profile.}
\end{subfigure}
\caption{\small Feature attribution and average speed reduction across clearance time. (a) Normalized first-stage SHAP importance for exit order ($n=111$) and oncoming-first speed reduction ($n=158$). (b) Solid line: weighted average of the two exit-order groups with a 95\% band. Dashed line: directly fitted clearance-only EBM. Circles: observed bin means, with each bin's sample size.}
\label{fig:clearance-profile}
\vspace{-6mm}
\end{figure*}
\subsection{Prediction of Exit Order and Pre-entry Speed Reduction}

Among the 111 positive-clearance encounters used for exit-order prediction, the oncoming vehicle exited the conflict region first in 71 encounters. The SHAP-selected EBM distinguished the exit orders with AUC 0.924 and log loss 0.323 in leave-one-driver-out evaluation (Fig.~\ref{fig:choice-prediction}). The clearance-time logistic baseline achieved AUC 0.943 and log loss 0.299 (Table~\ref{tab:choice}), indicating that clearance time alone provides strong crossing-order discrimination in this setting. The SHAP-selected EBM had 0.024 higher log loss than the baseline (95\% driver-cluster interval [$-0.024$, 0.087]), providing no clear evidence of a predictive advantage for either model.

Exit-order prediction does not specify the amount of pre-entry speed reduction in an individual encounter. Across all 198 conflict encounters, the SHAP-selected EBM's speed reduction forecast at 55~m had $R^2=0.294$, RMSE 15.80, and MAE 12.45. At 30~m, $R^2$ increased to 0.619, while RMSE and MAE decreased to 11.62 and 8.93 (Fig.~\ref{fig:slowing-forecast}; Table~\ref{tab:forecast}). These results show that speed reduction forecasts remain uncertain at earlier observation distances and improve as the vehicle approaches the intersection. Later forecasts incorporate observed slowing and acceleration, so their improved performance reflects additional information about the ongoing maneuver rather than better prediction from the initial state alone.

The fixed-feature EBM had the higher point-estimate $R^2$ at all four distances. At 30~m, its RMSE was 10.76 and $R^2$ was 0.674; the paired $R^2$ difference was 0.054 (95\% interval [0.0003, 0.131]). It also achieved lower RMSE at all four distances, although its MAE was slightly higher at 55 m. The momentum baseline also improved when closer to the entry, whereas the clearance-only gap curve showed little improvement (Table~\ref{tab:forecast}). Each continuous forecast uses the held-out driver's conflict-free trials to construct the reference profile, so the result includes driver-specific reference calibration.

We next matched the SHAP-selected EBM's crossing-order and speed reduction predictions by driver and scenario. The matching was one-to-one and included all 14 drivers. For the predictions where crossing-order was incorrectly predicted, speed reduction MAE was 23.70 among the 16 encounters. On the other hand, for encounters where crossing order was correctly predicted,  speed reduction MAE was 14.46 among the 95 encounters. The difference was 9.23 (95\% driver-cluster interval [2.32, 15.70]). Incorrect crossing-order predictions were associated with larger speed reduction errors. However, correct classification did not guarantee a small speed reduction error. This retrospective association does not establish causality between the prediction errors.

\subsection{Average Speed Reduction Across Clearance Time}
We next examine whether the average pre-entry speed reduction pattern across clearance
time can be described by combining the two observed crossing-order
groups, each with its own speed reduction relationship. Fig.~\ref{fig:clearance-profile}(a) shows that first-stage SHAP ranking assigns substantial importance to clearance time for exit order and speed reduction (slowing). Clearance time was included alongside the raw kinematic variables. These rankings describe the fitted models and do not establish causal effects or the irrelevance of other variables.

\begin{figure}[t]
\centering
\includegraphics[width=\columnwidth]{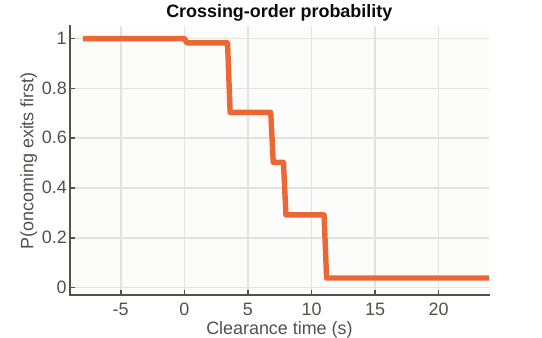}
\caption{\small Estimated probability that the oncoming vehicle exits the conflict region first. It is set to one at nonpositive clearance time, so that range is not independently learned from the data.}
\label{fig:crossing-probability}
\vspace{-2mm}
\end{figure}

\begin{figure}[h]
\centering
\includegraphics[width=\columnwidth]{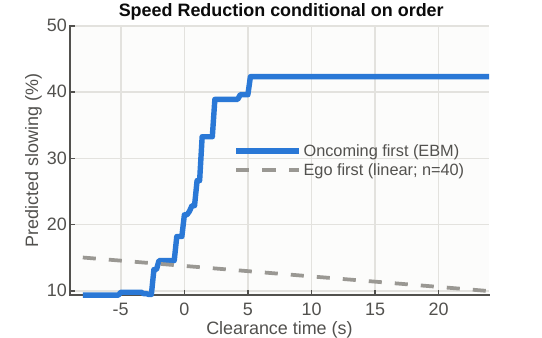}
\caption{\small Predicted speed reduction (slowing) within each observed crossing-order group: 158 oncoming-first encounters support the EBM curve and 40 ego-first encounters support the linear curve. Component-level uncertainty bands were not estimated.}
\label{fig:conditional-slowing}
\vspace{-6mm}
\end{figure}

Fig.~\ref{fig:clearance-profile}(b) compares two descriptions of this speed reduction pattern. The solid line is the weighted reconstruction in~\eqref{eq:mixture}, using the crossing-order probability and conditional speed reduction curves shown in Figs.~\ref{fig:crossing-probability} and~\ref{fig:conditional-slowing}. The dashed line is a separate EBM fitted directly from clearance time, without separating exit-order groups. The circles are observed bin means. Both fitted curves rise and then fall across clearance time. Bin sizes range from 4 to 33 encounters, indicating uneven support across clearance time. The shaded band shows uncertainty in the average composite curve, not a prediction interval for an individual encounter.

\subsection{Crossing-Order Components of Average Speed Reduction}

The two fitted components show how exit order contributes to the average profile. As clearance time increases, the fitted probability of oncoming-first crossing order decreases (Fig.~\ref{fig:crossing-probability}), while speed reduction within that group increases over part of the range (Fig.~\ref{fig:conditional-slowing}). In ~\eqref{eq:mixture}, this changing probability determines the relative contribution of each group's speed reduction curve. Together, these fitted relationships produce the non-monotonic average speed reduction profile shown in Fig.~\ref{fig:clearance-profile}(b). This is a statistical description of the observations, not an inferred sequence of driver decisions.


We assess whether the reconstructed curve's interior maximum is robust to alternative group-specific speed reduction models. With quadratic oncoming-first and linear ego-first curves, the maximum remained within the observed range under driver-level resampling. However, using linear oncoming-first and constant ego-first curves placed the maximum at the lower observed boundary in 99.7\% of resamples. Only four oncoming-first encounters from four drivers lie between 8 and 13~s of clearance time. Thus, the reconstruction describes the broad pattern but does not establish a stable clearance-time peak for speed reduction.

%% file: content/6_conclusion.tex
This study evaluated the prediction of crossing-order and pre-entry speed reduction in unprotected left-turn interactions. Clearance-time logistic regression achieved an AUC of 0.943 for crossing-order prediction, with no demonstrated improvement from the SHAP-selected EBM. Speed reduction forecasts improved as more vehicle motion became observable closer to conlfict region, with the SHAP-selected EBM's $R^2$ increasing from 0.294 at 55 m to 0.619 at 30 m. The fixed-feature EBM achieved higher point-estimate $R^2$ at all four distances.

On matched encounters, speed reduction MAE was 23.70 percentage points when crossing order was incorrectly predicted, compared with 14.46 points when correctly predicted. Nevertheless, correct exit-order classification did not guarantee a accuracy of speed reduction prediction. Thus, although the prediction errors were associated, correct crossing-order classification did not guarantee precise speed reduction prediction.

The descriptive reconstruction showed how crossing-order probabilities and group-specific speed reduction combine to describe the average speed reduction profile across clearance time. However, the interior maximum was sensitive to the fitted group-specific models and cannot be established as a stable behavioral feature. Together, these findings highlight the value of evaluating crossing order and speed reduction separately, while retaining simple baseline models to assess the benefits of additional vehicle-state information.

The study is limited by its small cohort of 14 drivers, single intersection scenario, and reliance on driver-specific reference calibration. Consequently, the results do not establish causal behavioral mechanisms or generalization beyond the tested setting. Future work should examine these relationships across diverse traffic interactions and evaluate prediction without requiring reference data from held-out drivers.

%% file: references.bib
@inproceedings{cui2022interpretation,
  title={An interpretation framework for autonomous vehicles decision-making via SHAP and RF},
  author={Cui, Zhihao and Li, Meng and Huang, Yanjun and Wang, Yulei and Chen, Hong},
  booktitle={2022 6th CAA international conference on vehicular control and intelligence (CVCI)},
  pages={1--7},
  year={2022},
  organization={IEEE}
}

@article{li2023explaining,
  title={Explaining a machine-learning lane change model with maximum entropy Shapley values},
  author={Li, Meng and Wang, Yulei and Sun, Hengyang and Cui, Zhihao and Huang, Yanjun and Chen, Hong},
  journal={IEEE Transactions on Intelligent Vehicles},
  volume={8},
  number={6},
  pages={3620--3628},
  year={2023},
  publisher={IEEE}
}

@inproceedings{lou2013accurate,
  title={Accurate intelligible models with pairwise interactions},
  author={Lou, Yin and Caruana, Rich and Gehrke, Johannes and Hooker, Giles},
  booktitle={Proceedings of the 19th ACM SIGKDD international conference on Knowledge discovery and data mining},
  pages={623--631},
  year={2013}
}

@article{lundberg2017unified,
  title={A unified approach to interpreting model predictions},
  author={Lundberg, Scott M and Lee, Su-In},
  journal={Advances in neural information processing systems},
  volume={30},
  year={2017}
}

@article{kuznietsov2024explainable,
  title={Explainable AI for safe and trustworthy autonomous driving: A systematic review},
  author={Kuznietsov, Anton and Gyevnar, Balint and Wang, Cheng and Peters, Steven and Albrecht, Stefano V},
  journal={IEEE Transactions on Intelligent Transportation Systems},
  volume={25},
  number={12},
  pages={19342--19364},
  year={2024},
  publisher={IEEE}
}

@inproceedings{abdelraouf2023interaction,
  title={Interaction-aware personalized vehicle trajectory prediction using temporal graph neural networks},
  author={Abdelraouf, Amr and Gupta, Rohit and Han, Kyungtae},
  booktitle={2023 IEEE 26th International Conference on Intelligent Transportation Systems (ITSC)},
  pages={2070--2077},
  year={2023},
  organization={IEEE}
}

@article{aas2021explaining,
  title={Explaining individual predictions when features are dependent: More accurate approximations to Shapley values},
  author={Aas, Kjersti and Jullum, Martin and L{\o}land, Anders},
  journal={Artificial Intelligence},
  volume={298},
  pages={103502},
  year={2021},
  publisher={Elsevier}
}

@article{zhao2023unprotected,
  title={Unprotected Left-Turn Behavior Model Capturing Path Variations at Intersections},
  author={Zhao, Jing and Knoop, Victor L. and Sun, Jian and Ma, Zian and Wang, Meng},
  journal={IEEE Transactions on Intelligent Transportation Systems},
  volume={24},
  number={9},
  pages={9016--9030},
  year={2023},
  doi={10.1109/TITS.2023.3270962},
  publisher={IEEE}
}
